\documentclass[10pt,twocolumn,letterpaper]{article}

\usepackage[pagenumbers]{cvpr}

\usepackage{mathtools,amsthm}

\definecolor{cvprblue}{rgb}{0.21,0.49,0.74}
\usepackage[pagebackref,breaklinks,colorlinks,allcolors=cvprblue]{hyperref}

\title{FlashIn: Fast and Accurate Image Inversion for Real-time Image Editing}

\author{Guangzhi Wang}

\begin{document}
\maketitle
\begin{abstract}
Given an image and a descriptive prompt, image inversion seeks an initial noise sample that reconstructs the image when denoised. Denoising the same noise with a modified prompt enables text-guided image editing. Many iterative inversion methods require numerous steps, increasing latency and allowing reconstruction errors to accumulate. We propose \textit{FlashIn}, a learned inversion framework for real-time image editing with few-step generative models.
Synthetic images provide known noise targets for training, but a network trained solely on these pairs can lose fine details on real images. \textit{FlashIn} combines supervision in both noise and latent spaces with adversarial training that encourages reconstructed latents to follow the distribution of real image latents. The network can predict noise in one step or refine its prediction using previous reconstructions.
With Flux.1-Schnell and four inversion steps, \textit{FlashIn} takes 1.05 seconds on average for inversion and editing on a single GPU. On PIE-Bench, it achieves a background PSNR of 31.91~dB and an edited-region CLIP similarity of 23.94.

\end{abstract}

\suppressfloats[t]
\begin{figure}[t]
  \centering
  \includegraphics[width=1.0\linewidth]{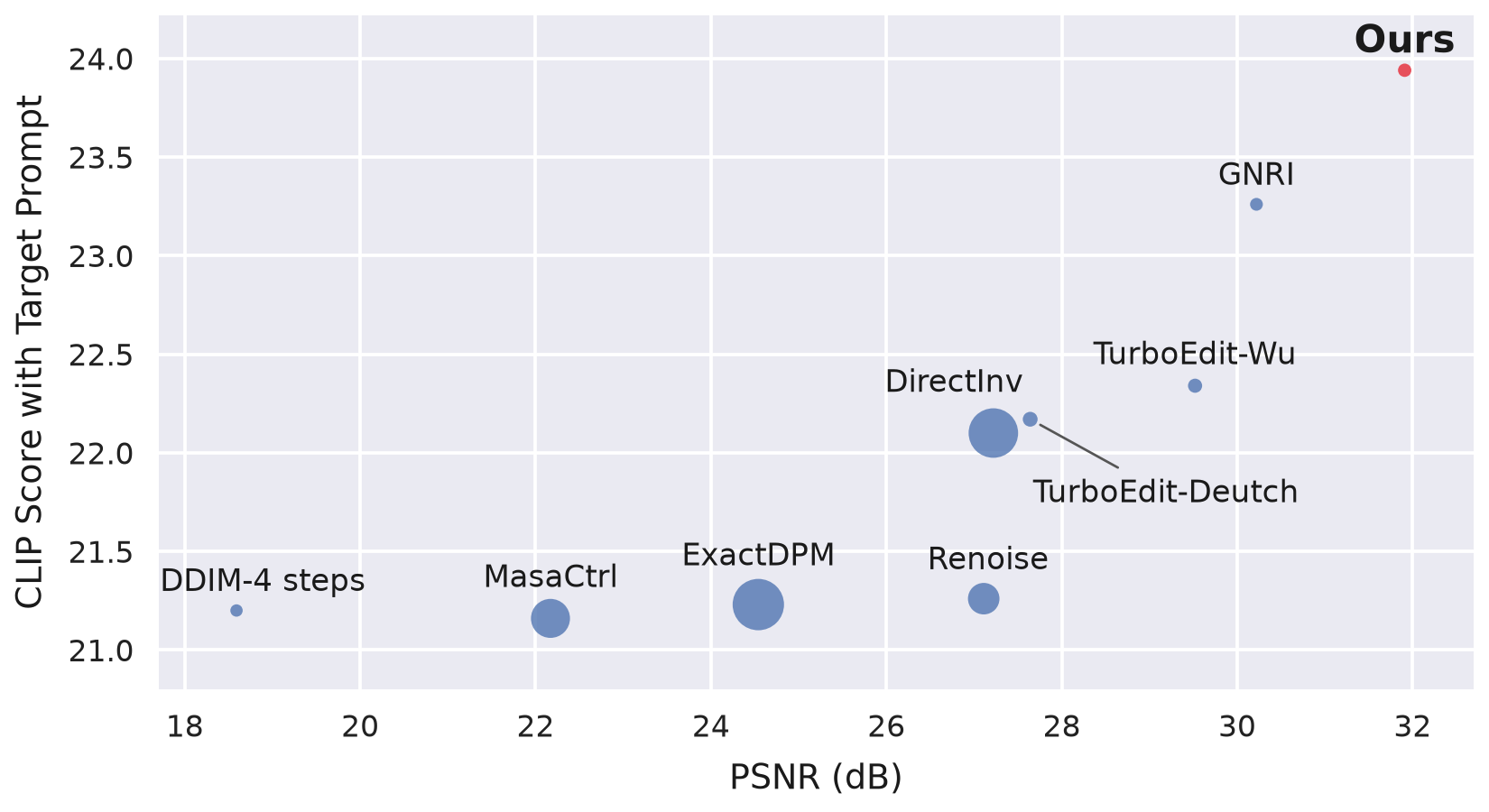}
\caption{Image editing on PIE-Bench~\cite{ju2023direct}. Circle area represents reported inversion plus generation time; hardware varies across methods (Table~\ref{tab:main}). FlashIn achieves the highest background PSNR and edited-region CLIP similarity to the target prompt among the methods shown.}\label{fig:speed_compare}
\end{figure}

\begin{figure*}[t]
    \centering
    \includegraphics[width=0.95\textwidth]{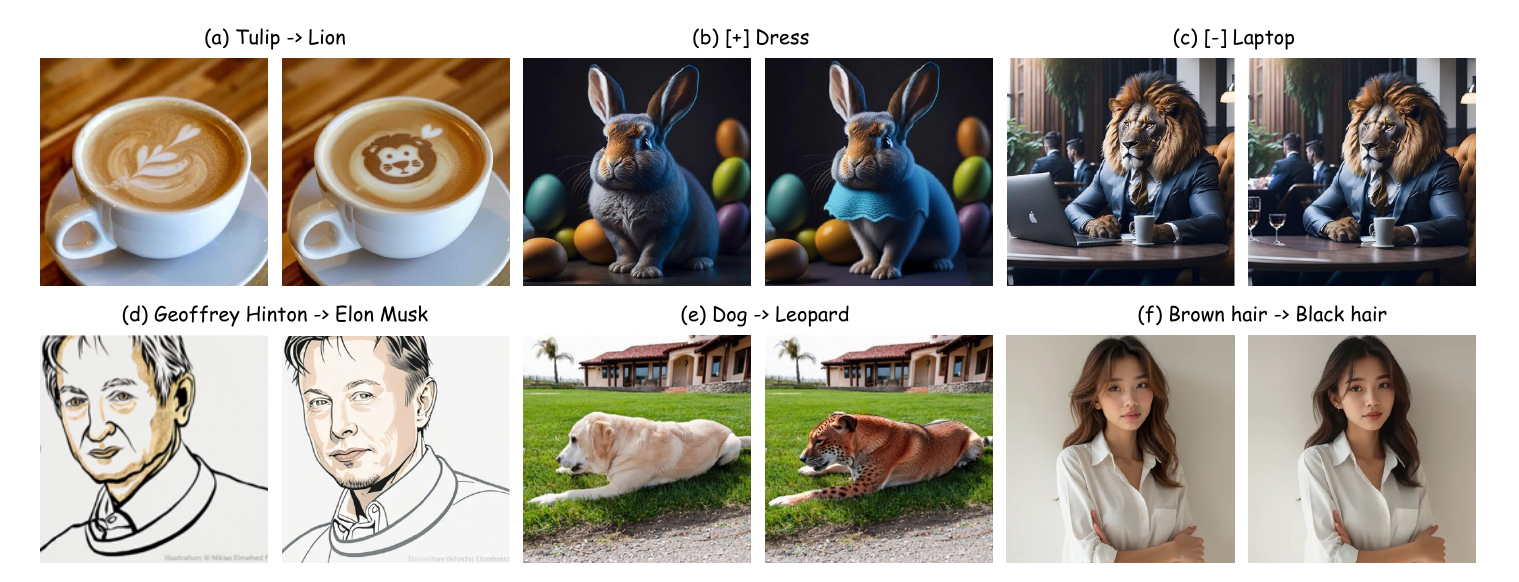}
    \caption{Our proposed inversion algorithm, \textit{FlashIn}, achieves fast and precise image inversion, enabling high-quality real-time image editing. In this figure, we illustrate various editing outcomes produced by our method, including (a) object change, (b) object addition, (c) object removal, (d) identity change, (e) content change and (f) attribute change.}
    \label{fig:teaser}
\end{figure*}

\section{Introduction}

Text-to-image diffusion models~\cite{rombach2022high_sd, podellsdxl, sauer2025adversarial_ADD_SDXLTURBO, flux} excel at generating diverse, high-quality images from textual prompts, revolutionizing the era of digital content creation. These models are often trained with large-scale and high-quality image-text pairs. In the denoising process, these models gradually denoise random Gaussian noise over multiple steps into the desired image that semantically follows the text prompt.
In contrast, the inversion process seeks to identify the initial noise that, when denoised, accurately reconstructs a given image. When denoised with an edited prompt, this inverted noise can be further used for image editing that largely preserves the unedited part in the original image.
Perfect inversion with modern text-to-image models remains challenging. The widely used DDIM Inversion~\cite{songdenoising_ddim} approximates the initial noise by reversing the DDIM scheduler but requires many steps. Errors accumulate along the inversion path, often causing artifacts and distortions in reconstructed and edited images.

Efforts to address these issues include optimization-based strategies~\cite{mokady2023null, pan2023effective} and network architecture modification\cite{Wallace_edict}, which improve upon traditional DDIM inversion but often introduces significant computational overhead. Recent rectified flow models\cite{esser2024scaling_sd3.5, flux} have inspired some methods for precise inversion using rectified flows\cite{wang2024taming, yang2024rfprior}. While these methods achieve significant advancements, they typically require long inversion trajectories. Furthermore, these methods are often specific to a certain type of scheduler, and are not applicable to diffusion models with a different scheduler.

To address these challenges, we introduce \textit{FlashIn}, a learned inversion method for real-time image editing. A trainable encoder can predict noise directly from an image~\cite{wu2025turboedit_eccv}, but real photographs come without a known seed. A reconstruction loss measures how well the predicted noise reproduces the image without specifying which noise sample the network should predict.

Synthetic images provide explicit targets. In its first training stage, SwiftEdit~\cite{nguyen2024swiftedit} pairs generated latents with their seed noise and supervises both noise prediction and latent reconstruction. We use the same two forms of supervision and ask how to preserve fine details when applying a few-step model to real images.

The distribution shift between synthetic and real images can lead to overly smooth reconstructions. Drawing on adversarial training for few-step generative models~\cite{sauer2025adversarial_ADD_SDXLTURBO, sauer2024fast_ladd, zhang2024sfv}, we train a discriminator to distinguish reconstructed latents from real image latents. This gives the inversion network a training signal from real images without requiring their seed noise.

The network can predict noise in a single step. For finer control, each subsequent step also takes the previous reconstruction as input~\cite{wu2025turboedit_eccv}. Figure~\ref{fig:teaser} illustrates edits with \textit{FlashIn} and Flux.1-Schnell~\cite{flux}. In our four-step setting, inversion and generation together take around one second per image on a single GPU.

Figure~\ref{fig:speed_compare} compares background preservation, alignment with the target prompt and editing time on PIE-Bench~\cite{ju2023direct}. Section~\ref{sec:exp} examines how the training objectives and the number of inversion steps affect the edits.

To summarize, our contributions are as follows:

\begin{itemize}
\item We combine paired noise and latent supervision with iterative refinement in a learned inversion framework for few-step flow models.

\item We train the inversion network with a latent discriminator to help preserve fine details in real images.

\item In our PIE-Bench~\cite{ju2023direct} comparison (Table~\ref{tab:main}), FlashIn ranks first on three of four background preservation metrics and on edited-region CLIP similarity.

\end{itemize}

\section{Related Work}
\subsection{Text-guided Image Editing}
Modern text-to-image diffusion models~\cite{rombach2022high_sd, podellsdxl, sauer2025adversarial_ADD_SDXLTURBO, flux, esser2024scaling_sd3.5} transform high-dimensional Gaussian noise into corresponding images, guided by textual prompts. The powerful generation capabilities of these models have opened new avenues for image editing. One approach, known as instructional image editing~\cite{brooks2023instructpix2pix, ge2024seededit, sheynin2024emuedit}, involves adapting a generation model to an editing model using paired images (i.e., before and after the editing process). This method often necessitates the construction of large-scale paired image datasets. Alternatively, another approach leverages the inherent capabilities of text-to-image models for image editing. It involves inverting an image into Gaussian noise along a predefined diffusion trajectory, such as that of DDIM~\cite{songdenoising_ddim}. Subsequently, an edited image is generated from this noise by feeding a modified prompt into the text-to-image model. These methods are generally tuning-free, with existing approaches focusing on enhancing editing fidelity and content preservation via attention modification and feature injection~\cite{hertzprompt2prompt, cao_2023_masactrl}.
However, a critical issue is that they are often limited by the inversion precision and efficiency, resulting in unsatisfactory editing quality and considerable computation overhead.

\subsection{Image Inversion}
Image inversion seeks a noise sample that reconstructs the input image when denoised with its prompt. An exact solution need not exist or be unique. DDIM inversion~\cite{songdenoising_ddim} approximates this mapping by reversing the DDIM schedule. It often requires tens of steps, and accumulated errors can reduce reconstruction quality.
For improving accuracy, null-text inversion~\cite{mokady2023null} optimizes the embedding of an empty string to better align the calculated inversion with the reverse diffusion process. EDICT~\cite{Wallace_edict} introduces invertible layers for calculating both forward and backward paths, which enhances accuracy but at the cost of increased computational overhead. ReNoise~\cite{garibi2024renoise} adopts a fixed-point iteration technique to improve inversion accuracy at each step, yet similarly introduces additional overhead.
TurboEdit~\cite{wu2025turboedit_eccv} conditions its inversion encoder on the input image and the previous reconstruction. SwiftEdit~\cite{nguyen2024swiftedit} first trains on synthetic pairs using noise regression and latent reconstruction, then adapts to real images with perceptual supervision and score distillation. FlashIn combines paired supervision with adversarial learning in latent space and supports iterative refinement.
Recently, with the widespread application of rectified flow models~\cite{esser2024scaling_sd3.5, flux}, several methods~\cite{wang2024taming,deng2024fireflowfastinversionrectified} have been proposed to enhance inversion accuracy using second-order approximations within solvers.

\subsection{Few-Step Text-to-Image Models}
The slow inference speed of diffusion models represents a significant challenge, motivating numerous efforts to enhance their efficiency. One prominent approach involves reducing the number of inference steps through distillation, often incorporating adversarial learning techniques~\cite{goodfellow2020gan} to improve generation quality at each step. ADD~\cite{sauer2025adversarial_ADD_SDXLTURBO} introduces a pixel-space discriminator using pretrained visual features~\cite{oquab2023dinov2} to encourage the distilled model to replicate the generation quality of the original model. LADD~\cite{sauer2024fast_ladd} extends this framework into latent space by leveraging generative features from a pretrained diffusion teacher for enhanced guidance. SDXL-Lightning~\cite{lin2024sdxllightning} further advances this approach by proposing additional training techniques to optimize the learning process. In our work, we also leverage adversarial learning to enhance the quality and detail of generated images within our few-step inversion-editing pipeline.

\begin{figure*}[t]
  \centering
  \vspace{1.0em}
  \includegraphics[width=1.0\linewidth]{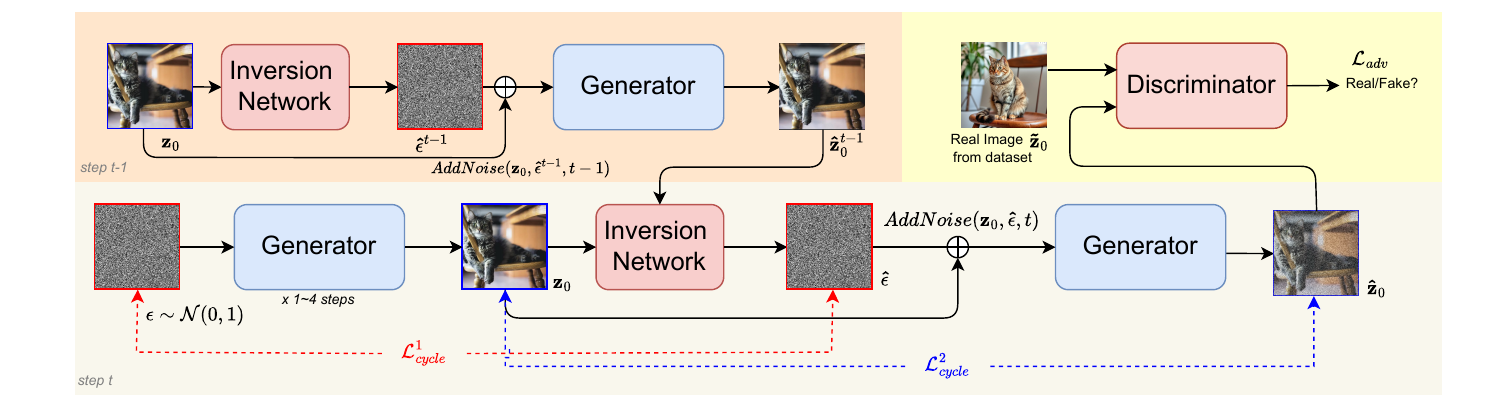}
  \caption{Overview of FlashIn. A sampled seed $\epsilon \sim \mathcal{N}(0,I)$ generates an image latent $\mathbf{z}_0$. The losses $\mathcal{L}_{cycle}^1$ and $\mathcal{L}_{cycle}^2$ supervise noise prediction and latent reconstruction, respectively. A discriminator compares reconstructed and real image latents. In multi-step inversion, the network also receives the previous reconstruction.}\label{fig:overall}
\end{figure*}

\section{Preliminaries}
In this section, we introduce the preliminaries for understanding our method. First, we will elaborate on the mathematical foundation of diffusion models. Then, we will show how the inversion is performed with different diffusion models.

\subsection{Latent Diffusion Models}
In latent diffusion models, an image $\mathbf{x}$ is first encoded into its latent representation with an encoder $\mathbf{z} = \mathcal{E}(\mathbf{x})$. In the forward pass, a clean latent $\mathbf{z}_0$ is mapped to a noisy latent $\mathbf{z}_t$:
\begin{equation}
    q(\mathbf{z}_t|\mathbf{z}_{t-1}) = \mathcal{N}(\mathbf{z}_t; \gamma_t\mathbf{z}_{t-1}, \beta_t\mathbf{I}),
\end{equation}
where $\beta_t, \gamma_t$ are defined by the scheduler (e.g., $\gamma_t = \sqrt{1 - \beta_t}$ in DDIM~\cite{songdenoising_ddim}); in flow-matching models with Euler scheduling, the forward interpolation is instead defined as $\mathbf{z}_t = (1 - \sigma_t)\mathbf{z}_0 + \sigma_t \boldsymbol{\epsilon}$.

In the reverse process, the latent is gradually denoised into a clean latent according to the schedule, thereby generating an image according to a text prompt $\mathbf{c}$. For DDIM scheduling, the denoising process can be written as
\begin{equation}\label{eq:ddim_denoise}
\begin{split}
    &\mathbf{z}_{t-1} = \sqrt{\frac{\alpha_{t-1}}{\alpha_t}}\mathbf{z}_t \\
    &+ \sqrt{\alpha_{t-1}}\!\left(\sqrt{\frac{1}{\alpha_{t-1}}-1} - \sqrt{\frac{1}{\alpha_t} -1}\right)\epsilon_\theta(\mathbf{z}_t, t, \mathbf{c}),
\end{split}
\end{equation}
where $\alpha_t = \prod_{i=1}^{t}(1 - \beta_i)$ and $\epsilon_\theta$ is a neural network for denoising.

When using the Euler scheduling, the update rule is as follows:
\begin{equation}
    \mathbf{z}_{t-1} = \mathbf{z}_t + (\sigma_{t-1} - \sigma_t)v_\theta(\mathbf{z}_t, t, \mathbf{c}),
\end{equation}
where $\sigma_t$ are scheduling parameters and $v_\theta$ is the network trained to predict the velocity.

The denoised latent can be converted into pixel space with a pretrained decoder $\mathbf{x}^{\prime} = \mathcal{D}(\mathbf{z}_0)$.

\subsection{Diffusion Inversion}
Inversion seeks a noise sample $\mathbf{z}_T$ that reconstructs the clean latent $\mathbf{z}_0$ when denoised.
With the DDIM scheduler, the inversion can be written as
\begin{equation}\label{eq:ddim_inversion}
\begin{split}
    &\mathbf{z}_{t+1} = \sqrt{\frac{\alpha_{t+1}}{\alpha_t}}\mathbf{z}_{t} \\
    &+ \sqrt{\alpha_{t+1}}\!\left(\sqrt{\frac{1}{\alpha_{t+1}}-1} - \sqrt{\frac{1}{\alpha_t} -1}\right)\epsilon_\theta(\mathbf{z}_{t}, t, \mathbf{c}).
\end{split}
\end{equation}

This process is also applicable to other schedulers. For example, with Euler scheduler, the inversion can be approximated as
\begin{equation}\label{eq:euler_inverse}
    \mathbf{z}_t = \mathbf{z}_{t-1} + (\sigma_t - \sigma_{t-1})v_{\theta}(\mathbf{z}_{t-1}, t, \mathbf{c}).
\end{equation}

Equations~\ref{eq:ddim_inversion} and~\ref{eq:euler_inverse} approximate the inverse updates. Errors can accumulate along the trajectory and introduce artifacts in reconstructions and edits.

\section{FlashIn: Methodology}
Figure~\ref{fig:overall} illustrates how \textit{FlashIn} combines supervision on synthetic noise--latent pairs with adversarial training on real image latents. We first describe single-step inversion, then explain how the discriminator and iterative refinement help preserve fine details.

\subsection{Cycle-Consistent Inversion Network Training}
Given a single-step text-to-image model $G$ that generates a clean latent $\mathbf{z}_0 = G(\epsilon, \mathbf{c}, T)$ using initial noise $\epsilon \sim \mathcal{N}(0, I)$ and text prompt embedding $\mathbf{c}$, our goal is to train a neural network $F$ to predict the seed noise $\hat{\epsilon} = F(\mathbf{z}_0, \mathbf{c}, T)$. This enables single-step inversion, and image editing can be performed with a new prompt $\mathbf{c}^\prime$ as follows:
\begin{equation}
    \mathbf{z_0^\prime} = G(F(\mathbf{z}_0, \mathbf{c}, T), \mathbf{c}^\prime, T)
\end{equation}

When the seed is unknown, one can train $F$ with a reconstruction loss and a regularizer, as in TurboEdit~\cite{wu2025turboedit_eccv}:
\begin{equation}
    \mathcal{L}_{full} = \mathcal{L}_{recon} + \mathcal{L}_{reg}.
\end{equation}

The reconstruction loss $\mathcal{L}_{recon}$ aims to reconstruct the original latent from the inverted noise under the same conditions:
\begin{equation}
    \mathcal{L}_{recon} = \left\|\mathbf{z}_0 - G(F(\mathbf{z}_0, \mathbf{c}, T), \mathbf{c}, T)\right\|_2^2.
\end{equation}

Let $q_F$ denote the distribution of the predicted noise. Gaussian regularization takes the form
\begin{equation}
    \mathcal{L}_{reg} = D_{\mathrm{KL}}\!\left(q_F \,\|\, \mathcal{N}(0,I)\right),
\end{equation}
where $D_{\mathrm{KL}}$ denotes the KL divergence. We use $\hat{\epsilon}$ for a noise sample obtained by reparameterization~\cite{kingma2014vae}. The generator $G$ remains frozen.

Neither term specifies a target noise sample for an individual image. Reconstruction provides feedback through $G$, while the regularizer constrains the noise distribution.

For synthetic images, we can instead retain the sampled seed $\epsilon$ paired with each generated latent $\mathbf{z}_0 = G(\epsilon,\mathbf{c},T)$. We predict $\hat{\epsilon}=F(\mathbf{z}_0,\mathbf{c},T)$ and reconstruct $\hat{\mathbf{z}}_0=G(\hat{\epsilon},\mathbf{c},T)$.

As in the first stage of SwiftEdit~\cite{nguyen2024swiftedit}, we supervise both noise regression and latent reconstruction. We refer to their sum as the cycle-consistency loss:
\begin{align}
\label{eq:cycle}
    \mathcal{L}_{cycle} &= \mathcal{L}_{cycle}^1 + \mathcal{L}_{cycle}^2 \\
    &= \left\|\mathbf{\epsilon} - \mathbf{\hat{\epsilon}}\right\|_2^2 + \lambda \left\|\mathbf{z}_0 - \mathbf{\hat{z}}_0\right\|_2^2,
\end{align}
where $\lambda$ is a hyper-parameter balancing the two terms.

\begin{figure*}[ht]
    \centering
    \includegraphics[width=0.92\textwidth]{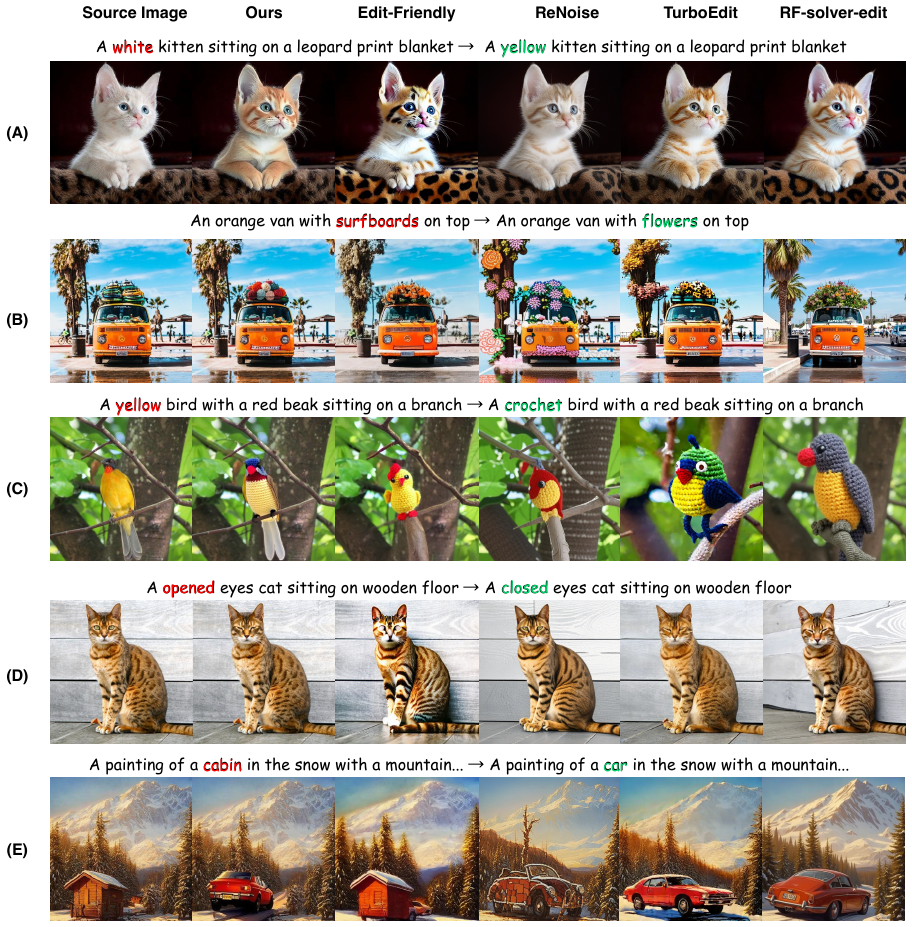}
    \caption{Qualitative comparison on PIE-Bench~\cite{ju2023direct}. Examples (A, B) highlight background preservation and (C, D, E) illustrate how closely the edits follow the target prompt. The ReNoise result in (A) was regenerated for this revision using SDXL-Turbo with four inversion and four generation steps.}
    \label{fig:qualit}
\end{figure*}

\begin{table*}[ht]
    \centering
    \vspace{0.5em}

    {
    \begin{tabular}{l cccc cc cc}
    \toprule
     & \multicolumn{4}{c}{Background Preservation} & \multicolumn{2}{c}{CLIP Similarity} & \multicolumn{2}{c}{Efficiency} \\
    & PSNR & LPIPS & MSE & SSIM & Whole & Edited & Inverse (s) & Forward (s) \\
    Method &$\uparrow$ & $\times10^3$$ \downarrow$ & $\times10^4$$ \downarrow$ & $\times10^2$$\uparrow$ &$\uparrow$ &$\uparrow$ &$ \downarrow$ &$ \downarrow$ \\
    \midrule
    DDIM-4 steps~\cite{songdenoising_ddim} & 18.59 & 177.96 & 184.69 & 66.86 & 23.62 & 21.20 & \textbf{0.454} & 0.445 \\
    DirectInv~\cite{ju2023direct} & 27.22 & 54.55 & 32.86 & 84.76 & 25.02 & 22.10 & 10.14 & 4.3 \\
    MasaCtrl~\cite{cao_2023_masactrl} & 22.17 & 106.62 & 86.97 & 79.67 & 23.96 & 21.16 & 4.14 & 4.83 \\
    Renoise~\cite{garibi2024renoise} & 27.11 & 49.25 & 31.23 & 72.30 & 23.98 & 21.26 & 5.41 & 0.445 \\
    ExactDPM~\cite{Hong_2024_CVPR_exactdpm} & 24.54 & 59.88 & 36.49 & 69.18 & 23.77 & 21.23 & 15.11 & 0.445 \\
    TurboEdit-Deutch~\cite{deutch2024turboedittextbasedimageediting} & 27.64 & 52.31 & 37.89 & 78.52 & 24.33 & 22.17 & 0.671 & 0.621 \\
    TurboEdit-Wu~\cite{wu2025turboedit_eccv} & 29.52 & 44.74 & 26.08 & 91.59 & 25.05 & 22.34 & 0.668 & 0.508 \\
    GNRI~\cite{samuel2024lightningfastimageinversionediting} & 30.22 & 40.15 & 20.10 & \textbf{98.66} & \textbf{26.15} & 23.26 & 0.521 & 0.445 \\
    \midrule
    \textit{FlashIn} (Ours) & \textbf{31.91} & \textbf{32.11} & \textbf{15.51} & 88.76 & 25.67 & \textbf{23.94} & 0.666 & \textbf{0.382}  \\
    \bottomrule
    \end{tabular}
    }
    \vspace{-1em}
    \caption{Image editing on PIE-Bench~\cite{ju2023direct}. The timings for DDIM, ReNoise, ExactDPM and GNRI match those reported in~\cite{samuel2024lightningfastimageinversionediting}; those for DirectInv, MasaCtrl and TurboEdit-Wu match~\cite{wu2025turboedit_eccv}. Hardware varies across methods. Bold indicates the best reported value in each column.}\label{tab:main}
\end{table*}

\subsection{Adversarial Training for Detail Preservation}
Synthetic pairs provide explicit noise targets, but the gap between generated and real images can lead to overly smooth reconstructions of real inputs.
Inspired by adversarial training in few-step diffusion distillation~\cite{sauer2024fast_ladd, sauer2025adversarial_ADD_SDXLTURBO, luo2024yoso}, we use a discriminator $D$ to provide a training signal from real images without requiring their seed noise.

The discriminator loss $\mathcal{L}_{adv}^{D}$ trains $D$ to distinguish reconstructed latents $\hat{\mathbf{z}}_0$ from real image latents $\tilde{\mathbf{z}}_0$. With $G$ frozen, we update $F$ through $G$ using $\mathcal{L}_{adv}^{F}$ to make the reconstructions appear real to $D$. Unlike the cycle loss, which uses paired targets, this adversarial term encourages the reconstructed latents to match the distribution of real image latents.

We alternate updates of $F$ and $D$ using the objectives
\begin{equation}
    \mathcal{L}_{F} = \mathcal{L}_{cycle} + \mathcal{L}_{reg} + \mathcal{L}_{adv}^{F}, \qquad \mathcal{L}_{D} = \mathcal{L}_{adv}^{D}.
\end{equation}

We weight the three terms in $\mathcal{L}_F$ equally. We could not verify the exact form of the adversarial losses used in the original training runs.

\subsection{Multi-step Inversion and Generation}
Following iterative refinement in ReStyle and TurboEdit~\cite{alaluf2021restyle,wu2025turboedit_eccv}, we extend single-step inversion by conditioning each prediction on the previous reconstruction.

Let $t\in\{1,\ldots,K\}$ index the $K$ inversion steps. In place of the single noise time $T$ in Eq.~(6), we condition on the noise level $\sigma_t$ at each step. For $t>1$, the previous reconstruction is
\begin{equation}
    \mathbf{\hat{z}}_0^{t-1} = G(\text{AddNoise}(\mathbf{z}_0, \hat{\epsilon}_{t-1}, \sigma_{t-1}), \mathbf{c}, \sigma_{t-1}),
\end{equation}
where $\text{AddNoise}(\cdot, \cdot, \cdot)$ adds noise to the clean latent according to a predefined schedule. $\hat{\epsilon}_{t-1}$ represents the predicted noise in the last inversion step.
For the first inversion step, \textit{i.e.}, $t=1$, $ \mathbf{\hat{z}}_0^{t-1} $ is initialized as an all-zero latent.

To utilize the reconstructed latent, we double the input channels of $ F $. At each step $ t $, the inversion network receives both the true latent $ \mathbf{z}_0$ and the reconstructed latent from the previous step $ \mathbf{\hat{z}}_0^{t-1} $:
\begin{equation}
    \mathbf{\hat{\epsilon}}_t = F([\mathbf{z}_0; \mathbf{\hat{z}}_0^{t-1}], \mathbf{c}, \sigma_t),
\end{equation}
where $[\cdot;\cdot]$ means concatenation along the channel dimension.
This allows $ F $ to take the result of the last inversion step into account,
thereby gradually improving the inversion accuracy through these steps.

For editing, we found that using all noise predictions gave slightly better results than using only $\hat{\epsilon}_K$ as the seed. We therefore start by denoising $\hat{\epsilon}_1$ with the target prompt $\mathbf{c}^\prime$. At each subsequent step $t$, we re-noise the edited latent from step $t-1$ with $\hat{\epsilon}_t$ at noise level $\sigma_t$, then denoise it with the same target prompt.

\section{Experiments}
\label{sec:exp}
\subsection{Implementation Details}
We trained our model based on the few-step image generation model Flux-Schnell~\cite{flux}.
The inversion network is initialized with 10 double blocks and 20 single blocks of the MMDiT. The discriminator's architecture is scaled to half the size of $F$.
The training was conducted on the LAION dataset~\cite{schuhmann2022laion} recaptioned using Qwen-VL~\cite{bai2023qwenvl}. Each model was trained for 100K steps at a learning rate of $1e-5$ for both the inversion network and the discriminator. $\lambda$ was set to 1.
We train with $K=4$ inversion steps, randomly sampling the noise level from $\{1.0,0.75,0.5,0.25\}$.
Following previous work~\cite{cao_2023_masactrl, wu2025turboedit_eccv}, both models are trained and tested with 512$\times$512 resolution.
We use four inversion steps with Flux-Schnell unless otherwise noted in the step-count ablation (Figure~\ref{fig:steps}).

\subsection{Quantitative Results}
To demonstrate the effectiveness and efficiency of our method, we quantitatively compared our methods with previous work. We elaborate on the compared baselines, editing effectiveness and time cost in this subsection.

\noindent\textbf{Compared Baselines.} We quantitatively compared our method with previous image editing methods on the PIE-Bench dataset~\cite{ju2023direct}, which includes a total of 700 images across 10 editing types. The evaluation metrics can be divided into two groups: \textit{i)} background preservation, assessed by PSNR, LPIPS, MSE, and SSIM between the source image and the edited image; and \textit{ii)} CLIP similarity between the edited image and the target prompt, measured for both the whole image and the edited region separately. We also report the time cost of both the inverse and forward processes.
We compared our method with several state-of-the-art editing methods, including those based on standard DDIM Inversion~\cite{songdenoising_ddim}, DirectInv~\cite{ju2023direct}, and an attention-based injection method MasaCtrl~\cite{cao_2023_masactrl}. Additionally, we compared our method with gradient-based approaches~\cite{Hong_2024_CVPR_exactdpm}, fixed-point-based methods such as Renoise~\cite{garibi2024renoise}, Newton-Raphson-based inversion GNRI~\cite{samuel2024lightningfastimageinversionediting}, and training-based inversion methods like TurboEdit-Wu~\cite{wu2025turboedit_eccv}, as well as another fast image editing method TurboEdit-Deutch~\cite{deutch2024turboedittextbasedimageediting}.

\noindent\textbf{Editing Quality.} The comparison results are summarized in Table~\ref{tab:main}.
FlashIn achieves the highest background PSNR and the lowest LPIPS and MSE among the methods compared. Its PSNR exceeds that of GNRI by 1.69~dB (31.91 vs.\ 30.22). GNRI achieves the highest SSIM (98.66 vs.\ 88.76 for FlashIn).
For editing fidelity, \textit{FlashIn} achieves the highest edited-region CLIP similarity (23.94 vs. 23.26 for GNRI) and the second-highest whole-image CLIP similarity (25.67 vs. 26.15 for GNRI).

\noindent\textbf{Time Cost.} Averaged over the 700 PIE-Bench images on a single GPU, FlashIn takes 0.666~s for inversion and 0.382~s for generation, or 1.05~s in total. FlashIn has the shortest reported generation time in Table~\ref{tab:main}, although DDIM (0.90~s) and GNRI (0.97~s) have lower total latency. Timings across different GPUs are not directly comparable.

\subsection{Qualitative Results}
We qualitatively compare our method with recent image editing techniques on the PIE-Bench dataset~\cite{ju2023direct}. The results are illustrated in Figure~\ref{fig:qualit}. The compared methods include Edit-Friendly~\cite{huberman2024editfriendly}, ReNoise~\cite{garibi2024renoise}, TurboEdit~\cite{wu2025turboedit_eccv}, and RF-solver-edit~\cite{wang2024taming}.
We observe that existing editing methods primarily suffer from two main issues:
\begin{itemize}
\item In the illustrated examples, backgrounds are often unexpectedly edited. For instance, in Figure~\ref{fig:qualit} (A), the color of the blanket is altered unintentionally in the third column (Edit-Friendly), while ReNoise in the fourth column shifts the blanket pattern and only weakly edits the kitten's fur color.
\item As shown in Figure~\ref{fig:qualit} (D), the editing result produced by Edit-Friendly~\cite{huberman2024editfriendly} does not align well with the target prompt.
\end{itemize}
In contrast, our method achieves both effective editing with high alignment with target prompts and strong preservation of non-edited areas and elements in the source image.
This demonstrates the superiority of our approach in maintaining background integrity while ensuring precise and faithful edits.

\subsection{Ablation Studies}

We examine the effects of cycle consistency, adversarial training and the number of inversion steps.

\noindent\textbf{Training Strategies}
Table~\ref{tab:cycle} compares training objectives on PIE-Bench~\cite{ju2023direct}. With cycle consistency, background PSNR increases from 26.19 to 28.40~dB and edited-region CLIP similarity from 22.43 to 23.01. Adding adversarial training to this configuration further increases these scores to 31.91~dB and 23.94, respectively.

\begin{table}[t]
    \centering

    \resizebox{\columnwidth}{!}
    {
    \begin{tabular}{cc cc cc}
    \toprule
     & & \multicolumn{2}{c}{Background Preservation} & \multicolumn{2}{c}{CLIP Similarity} \\
    & & PSNR & SSIM & Whole & Edited  \\
    cycle & adversarial &$\uparrow$ & $\times10^2$$\uparrow$ &$\uparrow$ &$\uparrow$ \\
    \midrule
      & & 26.19 & 81.47 & 24.88 & 22.43 \\
    $\checkmark $ & & 28.40 & 85.39 & 25.32 & 23.01  \\
    $\checkmark $ & $\checkmark$ & \textbf{31.91} & \textbf{88.76} & \textbf{25.67} & \textbf{23.94} \\
    \bottomrule
    \end{tabular}
    }
    \vspace{-1em}
    \caption{Training objective ablation on PIE-Bench~\cite{ju2023direct}. The baseline (first row) uses a denoising loss and KL regularization.}\label{tab:cycle}
\end{table}

\noindent\textbf{Adversarial Training.}
\begin{figure}[t!]
  \centering
  \includegraphics[width=1.0\linewidth]{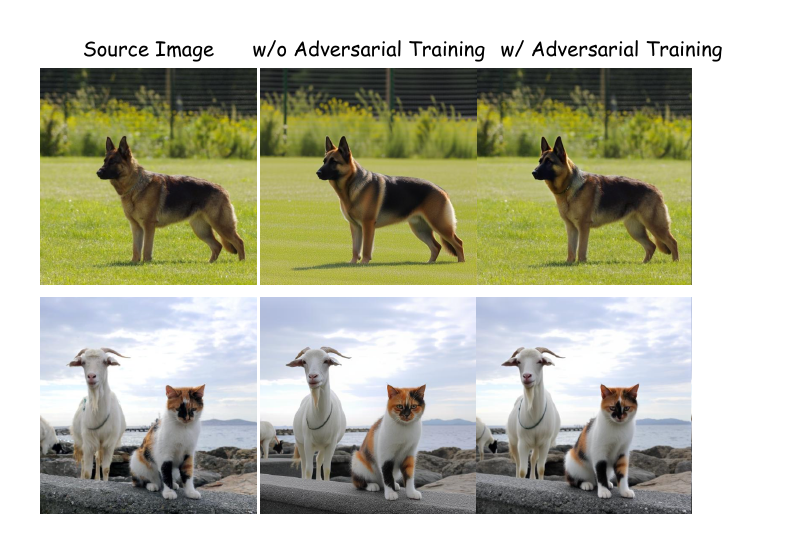}
  \vspace{-2em}
  \caption{Reconstructions with and without adversarial training. The examples highlight texture in the grass and rocks.
  }\label{fig:gan}
\end{figure}
In Figure~\ref{fig:gan}, the reconstructions with adversarial training show more visible texture in the grass and rocks. In the first row, for example, the grass appears smoother without adversarial training. These examples illustrate a difference in texture, but do not establish whether the finer details match those in the source image.

\begin{figure}[t!]
  \centering
  \includegraphics[width=1.0\linewidth]{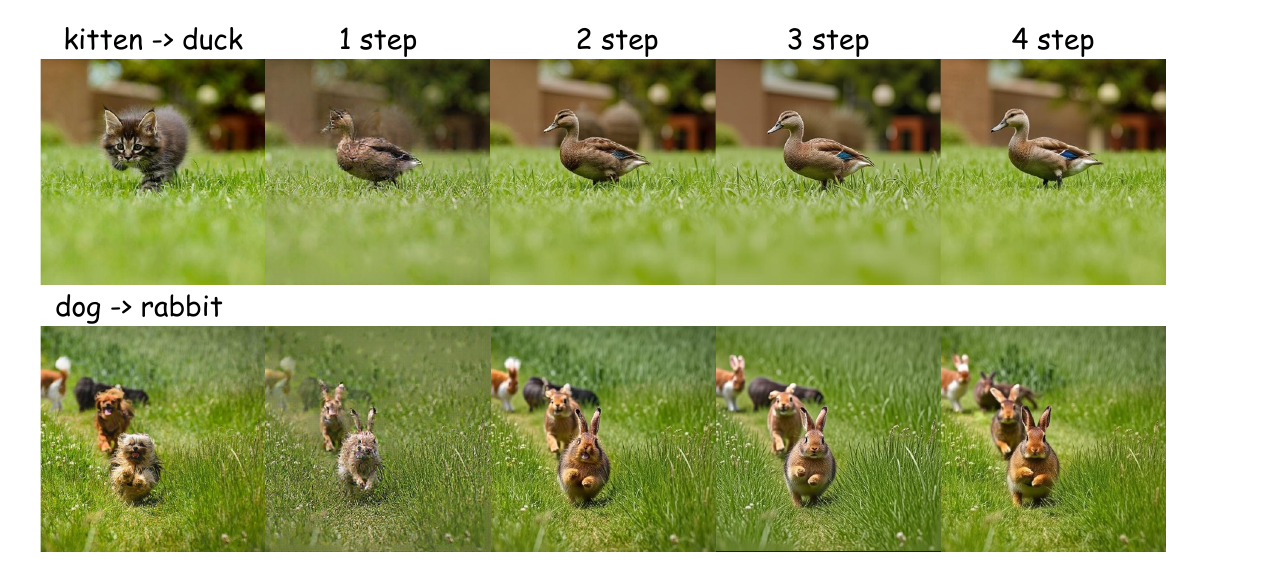}
  \vspace{-1.5em}
  \caption{Comparison of image editing with different inversion inference steps. The results are improved with more inference steps.
  }\label{fig:steps}
\end{figure}
\noindent\textbf{Impact of the number of Inference Steps}
We investigate how the number of inference steps affects the final editing results. As shown in Figure~\ref{fig:steps}, using only one inference step leads to blurry results that miss many details present in the original image.
With an increase in the number of inference steps, the quality of the results improves significantly, becoming clearer and more detailed. This demonstrates that a higher number of inference steps allows for better preservation and reconstruction of fine-grained details from the original image.

\begin{figure}[ht!]
\vspace{-1.0em}
\includegraphics[width=1.0\columnwidth]{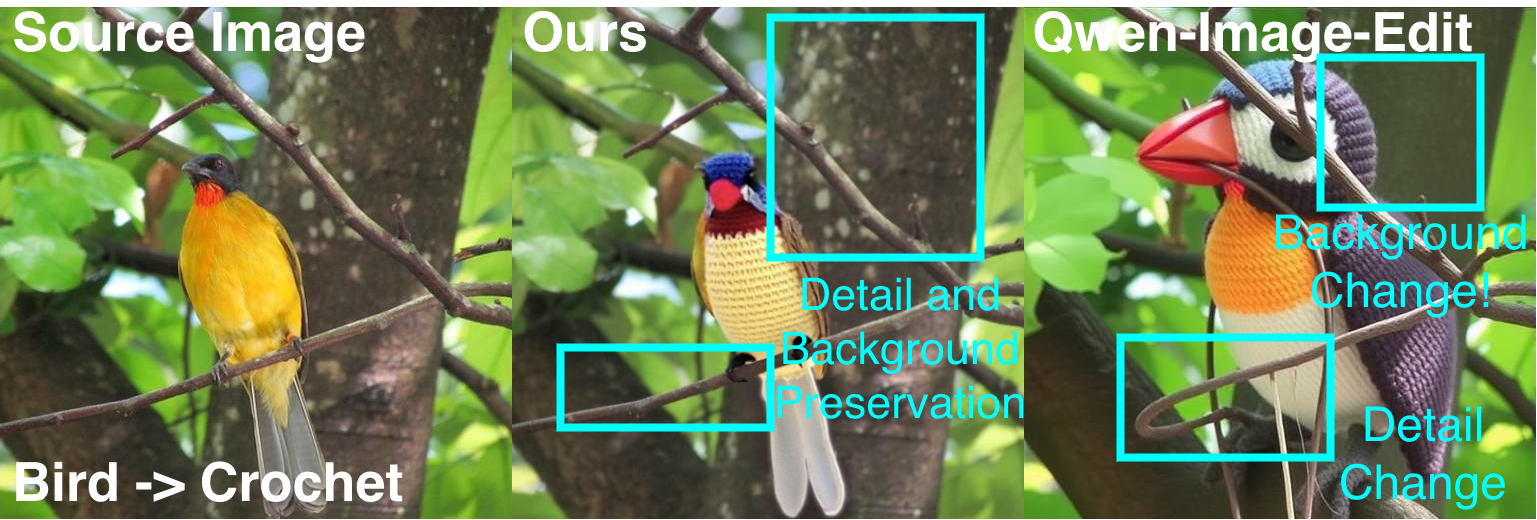}
\vspace{-1.5em}
\caption{Qualitative comparison between our method (Flux-Schnell + FlashIn) and the instruction-based image editor Qwen-Image-Edit~\cite{wu2025qwenimagetechnicalreport} on the PIE-Bench example from Figure~\ref{fig:qualit}~(C). While Qwen-Image-Edit alters background details, our method preserves the source structure and background fidelity.}\label{fig:compare_instruct}
\end{figure}

\begin{table}[ht!]
\vspace{-1.0em}
\centering
\resizebox{\columnwidth}{!}{\footnotesize
\setlength{\tabcolsep}{4pt}
\begin{tabular}{llcccc}
\toprule
Noise & Model & PSNR$^\uparrow$ & LPIPS$^{\times10^3\downarrow}$ & CLIP$^\uparrow$ & Time (s)$^\downarrow$ \\
\midrule
Ours & Flux-Schnell &         31.91 & 32.11 & 25.67 & 1.05\\
\midrule
Random & Flux-Kontext &       33.45 & 38.44 & 28.43 & 16.42    \\
Ours  & Flux-Kontext &        33.48 & 31.44 & 28.56 & 17.02    \\
\midrule
Random & Qwen-Image-Edit &    34.52 & 36.14 & 29.67 & 34.01 \\
Ours & Qwen-Image-Edit   &    34.67 & 31.22 & 29.85 & 34.67 \\
\bottomrule
\end{tabular}}
\vspace{-0.7em}
\caption{Effect of replacing random noise with FlashIn noise on PIE-Bench. Compare CLIP scores within each editor (Flux-Kontext~\cite{labs2025flux1kontextflowmatching} or Qwen-Image-Edit~\cite{wu2025qwenimagetechnicalreport}). The Flux-Schnell row reports whole-image CLIP from Table~\ref{tab:main} for reference. Time denotes total editing latency.}\label{tab:instruction}
\vspace{-1.0em}
\end{table}

\subsection{A Plug-In to General Image Editor}
Our FlashIn can further boost recent instruction-based image editing models, including Flux-Kontext~\cite{labs2025flux1kontextflowmatching} and Qwen-Image-Edit~\cite{wu2025qwenimagetechnicalreport}, whereby the inverted noise acts as an anchor to the source image. As shown in Table~\ref{tab:instruction}, integrating FlashIn into Flux-Kontext and Qwen-Image-Edit consistently improves their background preservation (LPIPS 38.44$\rightarrow$31.44 for Flux-Kontext and 36.14$\rightarrow$31.22 for Qwen-Image-Edit) with minimal extra latency. Moreover, as shown in Figure~\ref{fig:compare_instruct}, compared with standalone Qwen-Image-Edit, our method (Flux-Schnell + FlashIn) better preserves the source image background while following the editing instruction.

\section{Conclusion and Future Work}

FlashIn combines noise and latent supervision on synthetic pairs with adversarial learning from real image latents. It supports one to four inversion steps for interactive image editing. On PIE-Bench, our four-step configuration achieves the highest background PSNR and edited-region CLIP similarity among the methods in Table~\ref{tab:main}, with an average editing time of 1.05~s on a single GPU. For future work, we plan to extend our method to video inversion and editing.

\end{document}